%% file: main.tex
\documentclass[letterpaper,twocolumn,10pt]{article}
\usepackage[margin=0.75in,columnsep=0.25in]{geometry}
\usepackage{times,graphicx,amsmath,amssymb,algorithm,algorithmic,booktabs,placeins}
\usepackage[hyphens]{url}
\usepackage{natbib}
\usepackage[font=small,labelfont=bf]{caption}
\date{}
\title{\Large\bfseries ORGANIC-BO: Learning a Non-Additive Coupling-Graph Representation of the Search Space for Chemical Reaction Planning }
\input{authors.tex}
\begin{document}

\maketitle

\begin{abstract}
Incorporating semantic priors and predictive pseudo-labels into Bayesian optimization (BO), as in ChemBOMAS, helps accelerate chemical reaction planning under limited budgets. Although its tree partition implicitly captures non-additive dependencies, it lacks an explicit, revisable representation of pairing-level interactions, where specific variable combinations exhibit synergy or antagonism beyond individual effects. To learn a structured search-space representation that captures these dependencies, we propose Online Representation Graph of Adaptive Non-additive Inter-variable Couplings for BO (ORGANIC-BO), which organizes yield signals scattered across pseudo-labeled and measured conditions into a coupling graph (variables as nodes, signed interactions as edges) to guide search. ORGANIC-BO estimates active couplings via weighted cross-validation to distinguish synergistic and antagonistic pairings, unites favored pairings across intersecting edges into an overlapping candidate union with a decaying prior, and updates this representation each round alongside a real-data Gaussian process. Across four catalytic benchmarks sharing initial observations \(D_0\), ORGANIC-BO reduces the rounds to reach peak yield by 53\% on average (down from 10.55 rounds for ChemBOMAS). Reducing iterations at low computational cost, ORGANIC-BO offers a practical, sample-efficient method for automated reaction optimization and data-driven exploration.
\end{abstract}

\section{1 Introduction}

Discovering high-yielding reaction conditions in chemical synthesis requires finding optimal combinations of discrete variables---substrates, catalysts, ligands, bases, additives, and solvents---across large combinatorial pools \citep{shields2021bayesian,hase2021gryffin}. Bayesian optimization (BO) provides a sequential framework for this search by updating a probabilistic surrogate from measured yields to balance exploitation and exploration \citep{shields2021bayesian}; yet sparse early observations offer weak guidance over vast categorical spaces. Pretrained, domain-adapted large language models (LLMs) supply complementary semantic priors and predictive patterns before experimentation begins \citep{jablonka2024predictive,liu2024large}, enabling LLM-assisted BO to offset early data scarcity and identify peak-yielding conditions in far fewer iterations.

Prior studies have integrated domain knowledge, search-space structure, and foundation models into BO along two main lines. Classical extensions improve discrete sample efficiency by weighting acquisition with decaying belief densities in $\pi$BO \citep{hvarfner2022pibo}, or by organizing search via graph diffusion kernels \citep{oh2019combinatorial}, categorical trust regions \citep{wan2021think}, and learned partitioning trees in LA-MCTS \citep{wang2020learning}. Early LLM-assisted methods such as LLAMBO \citep{liu2024large} and BOPRO \citep{agarwal2025bopro} use prompting for warm-starting, surrogate evaluation, and candidate proposal, yet remain confined to unstructured, pointwise decisions. Combining both routes for chemistry, ChemBOMAS \citep{han2025chembomas} fuses semantic priors with pseudo-labels from a fine-tuned LLM regressor, partitioning the reaction space into a hierarchical tree and updating leaf priorities from feedback.

Although ChemBOMAS implicitly captures non-additive dependencies through hierarchical splits, its static, mutually exclusive tree structure can limit the efficient representation of overlapping interactions between specific variable levels. Grouping reagents by their individual effects is natural under \emph{additivity}, where the joint response is a sum of individual contributions. However, catalytic systems commonly exhibit strong \emph{non-additive couplings}, where a pair's joint yield deviates markedly from the additive sum through positive synergy or negative antagonism \citep{perera2018platform,ahneman2018predicting}, as when a ligand effective with one base or substrate fails with another.Representing such dependencies within a fixed hierarchy presents three challenges: (i) favorable pairings may require repeated subdivisions across branches; (ii) disjoint leaves can fragment overlapping couplings sharing a variable (e.g., ligand–base and ligand–substrate); and (iii) updating leaf priorities cannot revise the underlying partition. This motivates replacing static trees with an online-revisable, \emph{structured search-space representation of non-additive couplings} \citep{kambhampati2024modulo}.

To learn this representation, we propose Online Representation Graph of Adaptive Non-additive Inter-variable Couplings for Bayesian Optimization (ORGANIC-BO). ORGANIC-BO organizes yield signals from full-pool LLM pseudo-labels and upweighted measurements into a dynamic coupling graph with variables as nodes and supported signed interactions as edges. In each round, weighted nested cross-validation against an additive baseline selects active edges, while bootstrap estimation produces \emph{signed interaction tables} that separate synergistic from antagonistic pairings. Anchored to marginal main effects, favored pairings across intersecting edges merge into an \emph{overlapping candidate union} governed by a decaying composite graph prior \citep{hvarfner2022pibo}. Batch selection pairs this prior with a Gaussian process trained \emph{strictly on real measurements}---augmented by local neighbor probing and global fallbacks---while new observations overwrite pseudo-labels at higher weight to recalibrate the representation online without further LLM inference.

Our main contributions are summarized as follows:
\begin{itemize}
    \item We formulate a structured coupling-graph representation of combinatorial search spaces (variables as nodes, signed non-additive interactions as edges) that captures pair-specific synergies and antagonisms beyond static, mutually exclusive single-variable tree partitions.
    \item We develop ORGANIC-BO, a closed-loop BO framework that combines LLM pseudo-labels with real measurements to construct overlapping candidate regions, guide a real-data Gaussian process via a decaying graph prior, and update the coupling structure online.
    \item Across four catalytic reaction benchmarks, graph features better capture non-additive yield patterns on average under matched fitting complexity. ORGANIC-BO achieved the highest mean final best yield among the compared baselines on all four tasks and reduced the mean number of rounds to first attain each run's own final best yield by 53\% relative to ChemBOMAS (from 10.55 to 4.95).
\end{itemize}

\section{2 Related Work}
Sequential optimization over combinatorial chemical spaces---where discrete choices of substrates, ligands, bases, and solvents jointly govern yield \citep{shields2021bayesian,hase2021gryffin}---connects three areas reviewed below from the outer optimization loop to the inner coupling representation.

\paragraph{2.1 Prior- and LLM-Guided Bayesian Optimization}
Purely measurement-driven Gaussian process (GP) surrogates with EI or LogEI \citep{jones1998efficient,snoek2012practical,balandat2020botorch,ament2023unexpected} suffer from cold-start sparsity in large categorical reaction pools \citep{rankovic2024additive}, motivating two ways to inject external priors and LLMs. LLM- and prior-in-the-loop BO embeds beliefs or LLMs directly into BO components: $\pi$BO \citep{hvarfner2022pibo} and ColaBO \citep{hvarfner2024colabo} weight acquisition or posteriors with decaying user priors; LLAMBO \citep{liu2024large}, BOPRO \citep{agarwal2025bopro}, and ReasoningBO \citep{yang2025reasoningbo} prompt LLMs for warm-starting and candidate proposals; and recent variants adapt GP kernels or embeddings \citep{suwandi2025cake,rankovic2025gollum}, amortize optimum sampling \citep{decarvalho2025fibo}, or inject region-lifted preferences \citep{yuan2026lgbo}. LLMs as external predictive signals instead query domain-adapted or fine-tuned models \citep{jablonka2024predictive,zhang2025organic} for synthetic evaluations, as in ChemBOMAS pseudo-experiments \citep{han2025chembomas}, prompt surrogates \citep{ballew2025bollm}, online fine-tuned Thompson sampling \citep{menet2026tosfit}, and uncertainty-gated low-fidelity oracles in LABO \citep{chen2026labo}. Yet relying on \textit{pointwise candidate predictions} is vulnerable to yield-prediction noise, literature popularity bias \citep{beker2022literature}, and GP miscalibration on synthetic targets, while overlooking \textit{global cross-variable coupling patterns}. Following LLM-Modulo principles \citep{kambhampati2024modulo}, a more robust strategy keeps the GP strictly measurement-only and distills full-pool pseudo-evaluations into an explicit search-space structure---raising the question of how that structure should be represented.

\paragraph{2.2 Structured Representations of the Search Space}
Approaches that govern \textit{where} BO evaluates likewise follow two lines. Objective and kernel decompositions impose structural assumptions on the surrogate, evolving from disjoint additive GPs \citep{kandasamy2015additive} to MCMC-inferred partitions \citep{gardner2017discovering}, overlapping dependency graphs \citep{rolland2018overlapping}, tree graphs \citep{han2021tree}, Cartesian-product diffusion kernels in COMBO \citep{oh2019combinatorial}, and sparse variable selection \citep{eriksson2021saasbo,song2022mctsvs}---though decompositions learned solely from scarce real data often fail to beat random groupings \citep{ziomek2023random}. Domain partitioning and localized regions instead restrict sampling to promising subregions via trust regions in TuRBO \citep{eriksson2019turbo}, categorical or mixed neighborhoods in CASMOPOLITAN \citep{wan2021think} and Bounce \citep{papenmeier2023bounce}, learned MCTS trees in LA-MCTS \citep{wang2020learning}, level-set regions \citep{zhang2023roi}, or LLM-guided partitions in HOLLM \citep{schwanke2026hollm} and ChemBOMAS \citep{han2025chembomas}. However, kernel and configuration graphs \citep{rolland2018overlapping,oh2019combinatorial} specify \textit{which variables connect} in covariance structure without identifying \textit{which specific value pairings} are favorable or unfavorable. LA-MCTS learns hierarchical partitions using classifiers \citep{wang2020learning}. ChemBOMAS implicitly models interactions through hierarchical splits, but its disjoint leaves can fragment overlapping dependencies. Our revisable graph explicitly represents these dependencies through signed, combination-level deviations from additivity. 
\begin{figure*}[t]
\centering
\includegraphics[width=\textwidth]{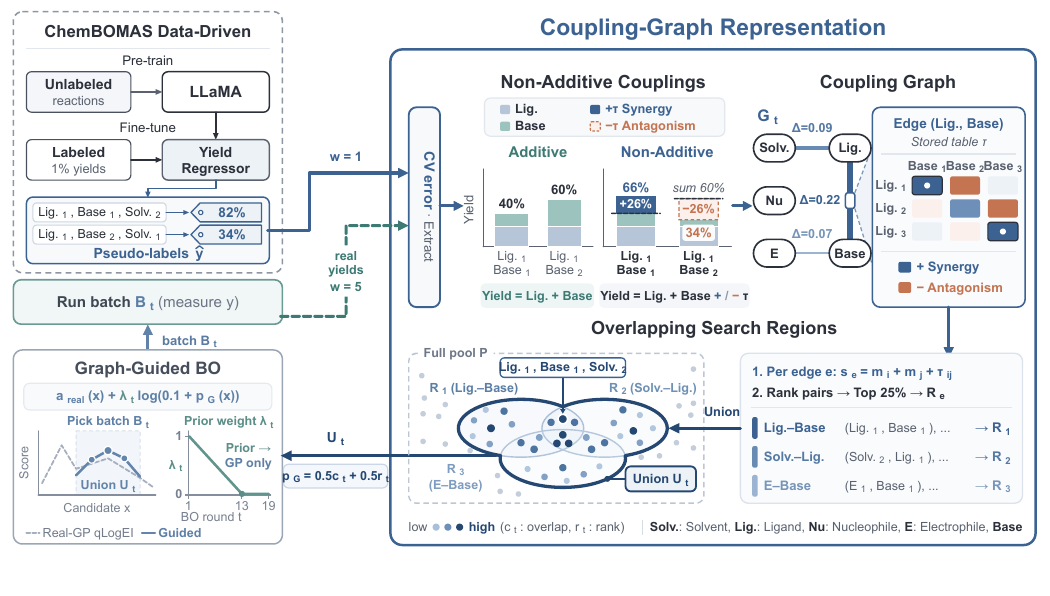}
\caption{\textbf{ORGANIC-BO: A dynamic coupling-graph framework for Bayesian optimization of chemical reactions.} The \textbf{graph construction module} combines LLM-generated pseudo-labels with experimental measurements to identify non-additive interactions and organize the search space into overlapping candidate regions. The \textbf{graph-guided BO module} integrates a decaying graph prior with a Gaussian process trained exclusively on real measurements to select promising experiments. New measurements iteratively refine the coupling graph, reshape candidate regions, and update the surrogate, forming a closed optimization loop. }
\label{fig:organic-overview}
\end{figure*}

\paragraph{2.3 Non-Additive Coupling and Interaction Modeling}
Modeling deviations from marginal additivity spans two main traditions. Factorial decomposition and sparse interaction regression formalize interactions as orthogonal cross-factor residuals via classical and functional ANOVA \citep{fisher1935design,hooker2004additive}, sparsity-enforcing hierarchical lasso estimators \citep{bien2013lasso,lim2015hierarchical}, and identifiable orthogonal additive GP kernels \citep{lu2022additive}. In organic synthesis, mechanistic linear models use explicit descriptor cross-terms to capture cooperative reagent--substrate couplings \citep{santiago2018mlr}, while re-analyses of C--N coupling predictors \citep{ahneman2018predicting,chuang2018comment} show that high accuracy can arise largely from additive reagent-identity main effects without capturing cross-variable non-additive interactions. Post-hoc interaction attribution extracts interaction strengths from fitted models via Friedman's H-statistic \citep{friedman2008rules}, pairwise-augmented GA$^2$M \citep{lou2013ga2m}, neural weight inspection \citep{tsang2018nid}, and game-theoretic Shapley interaction indices \citep{sundararajan2020shapley,fumagalli2023shapiq,muschalik2024treeshapiq}. These approaches primarily focus on interaction estimation or attribution, leaving open how to organize such dependencies for sequential optimization. ORGANIC-BO combines pseudo-labels and measurements to construct a revisable coupling graph whose overlapping regions guide experimental selection. 

\section{3 Methodology}
Let $\mathcal P\subseteq\mathcal X_1\times\cdots\times\mathcal X_d$ be the eligible pool of reaction conditions. Each $x\in\mathcal P$ specifies one level per variable, and an experiment reveals its yield $y(x)$. Given $n_0$ initial measurements and $T$ rounds of $B$ experiments each, our objective is to maximize the best yield observed within $n_0+BT$ evaluations.

A ligand may favor both a particular base and a particular solvent. A hierarchical tree can encode both interactions through successive splits, but a single leaf assignment does not explicitly preserve their separate memberships. A graph naturally represents both relationships through shared nodes and overlapping regions. 

ORGANIC-BO learns a graph whose edges carry signed interaction tables (Figure~\ref{fig:organic-overview}). Full-pool pseudo-labels (Section~3.1) and measurements reveal which pairs improve prediction beyond individual effects (Section~3.2). Each pair proposes a region, and overlapping regions contribute jointly to an acquisition prior (Section~3.3). New experiments revise region membership and update a Gaussian process (GP) fitted only to measured yields (Section~3.4, Algorithm~\ref{alg:organic_bo}).

\subsection{3.1 LLM Pseudo-Label Preliminaries}
Estimating a ligand--base interaction requires comparing the same ligand across bases and the same base across ligands. Early measurements may cover few such combinations. We use a large language model (LLM) to provide provisional yields for these comparisons.

\noindent Training and data separation.
Following ChemBOMAS~\citep{han2025chembomas}, we first adapt LLaMA 3.1-8B~\citep{grattafiori2024llama} to predict reaction conditions from reactant and product SMILES. We replace the proprietary Pistachio corpus with 50,000 public USPTO-Condition reactions. We then train a yield regressor on approximately 1\% of each reaction family and exclude these reactions from $\mathcal P$ before sampling $D_0$.

\noindent Full-pool coverage.
ChemBOMAS uses pseudo-labels to prioritize tree leaves. Here their role is to preserve crossed comparisons for graph estimation. Filtering out low predictions could remove the evidence needed to distinguish a favorable pairing from a generally strong ligand. We therefore compute $\hat y(x)$ once for every $x\in\mathcal P$, without filtering or clipping. The predictions stay fixed, but measured yields replace them in the data used to learn the graph.

\subsection{3.2 Non-Additive Inter-Variable Coupling Extraction}
Grouping levels by their individual effects can miss synergy or antagonism specific to a pairing. We first test whether a pair adds predictive information beyond all main effects. For supported pairs, we then estimate the direction and magnitude of the interaction at each level combination.

\noindent Evidence at round $t$.
Let $\mathcal O_{t-1}$ contain the measured condition--yield pairs available before round $t$, and let $D_{t-1}=\operatorname{dom}(\mathcal O_{t-1})$. Each condition enters graph estimation once. We use $(\tilde y_t(x),w_t(x))=(y(x),5)$ for $x\in D_{t-1}$ and $(\hat y(x),1)$ otherwise.

\noindent Additive reference and pairwise alternative.
We fit an additive reference and a separate alternative for each candidate pair on the same weighted responses.
\begin{equation}\label{eq:organic-models}
\begin{aligned}
\mathcal M_0(x)&=\mu^{(0)}+\sum_k m_k^{(0)}(x_k),\\
\mathcal M_{ij}(x)&=\mu^{(ij)}+\sum_k m_k^{(ij)}(x_k)+\tau_{ij}(x_i,x_j).
\end{aligned}
\end{equation}
The two models estimate their coefficients independently. Each comparison measures the gain over the same additive reference without conditioning on other interactions. The signed interaction $\tau_{ij}(a,b)$ measures the departure from the additive component of $\mathcal M_{ij}$ at levels $(a,b)$.

For $K_j=|\mathcal X_j|$, we encode level $a$ by $\phi_j(a)=\mathbf e_a-\mathbf 1/K_j$, where $\mathbf e_a$ is a unit vector. Concatenating these vectors gives the main-effect design $\Phi_0$. The additional features $\psi_{ij}(a,b)=\operatorname{vec}(\phi_i(a)\phi_j(b)^\top)$ ensure that every row and column of $\tau_{ij}$ sums to zero on the full level grid.

\noindent Screening for crossed comparisons.
We require $K_i,K_j\geq2$ and at least four residual degrees of freedom, $|\mathcal P|-\operatorname{rank}([\mathbf 1,\Phi_0])\geq4$. For each pair, a bipartite graph connects levels $a$ and $b$ whenever $(a,b)$ occurs in $\mathcal P$. We require at least one cycle, equivalently $|E|-|V|+c\geq1$ for $c$ connected components. A cycle permits a contrast in which additive row and column effects cancel. This graph screens the design for crossed comparisons. Its vertices are levels, whereas the learned coupling graph has variables as nodes.

\noindent Selecting variable pairs.
For every pair passing the screen, we compare weighted ridge fits on two repetitions of three-fold cross-validation. Within each outer training split, we select the penalty independently for each model from $\{0.1,1,10\}$ by three-fold weighted cross-validation. For both models in Eq.~\eqref{eq:organic-models}, we normalize training weights to mean one and minimize the weighted sum of squared errors plus $\rho\|\beta\|_2^2$ over all feature coefficients $\beta$ and an unpenalized intercept.

Let $L_0^{(k)}$ and $L_{ij}^{(k)}$ be the weighted validation MSEs on outer split $k$, with bars denoting means over six splits. We measure relative improvement and its consistency:
\begin{equation}\label{eq:organic-edges}
\begin{aligned}
\Delta_{ij}&=\frac{\bar L_0-\bar L_{ij}}{\max(\bar L_0,10^{-12})},\\
f_{ij}&=\tfrac16\textstyle\sum_{k=1}^{6}\mathbb I[L_{ij}^{(k)}<L_0^{(k)}],\\
E_t&=\{(i,j)\in\mathcal I:\Delta_{ij}\geq0.05,\ f_{ij}\geq2/3\}.
\end{aligned}
\end{equation}
Here $\mathcal I$ is the set of screened pairs. An edge requires at least a 5\% reduction in mean error and improvement on at least four splits. Each edge reflects predictive support from measured and pseudo-labeled data.

\noindent Estimating signed effects.
For each selected pair, we choose its ridge penalty by three-fold cross-validation on the full weighted dataset. We hold this penalty fixed across 16 bootstrap samples, each drawn uniformly with replacement from the pool rows and retaining their weights. Let $\hat\beta_{ij}^{(\ell)}$ denote the interaction coefficients of the refitted pair model in sample $\ell$. We average the resulting effects to reduce sensitivity to resampling:
\begin{equation}\label{eq:organic-table}
\hat\tau_{ij}(a,b)=\frac{1}{16}\sum_{\ell=1}^{16}
\psi_{ij}(a,b)^\top\hat\beta_{ij}^{(\ell)}.
\end{equation}
A positive entry raises the pair model's prediction above its additive component, while a negative entry lowers it. The same edge can therefore encode synergy for one ligand--base combination and antagonism for another. To give all edges a common baseline, we select the ridge penalty by three-fold weighted cross-validation and refit $\mathcal M_0$ on all weighted rows to obtain $\hat m_j$.

\subsection{3.3 Signed Coupling-Graph Representation}
We represent the search space at round $t$ by the attributed graph $\mathcal G_t=\bigl(V,E_t,\{\hat m_j\}_{j\in V},\{(w_e,\hat\tau_e)\}_{e\in E_t}\bigr)$. Each node $j\in V=\{1,\ldots,d\}$ carries its main-effect function. For $e=(i,j)$, the positive weight $w_e=\max(\Delta_{ij},10^{-6})$ measures predictive gain. The table $\hat\tau_e=\hat\tau_{ij}$ carries the signs. This distinction lets a well-supported edge favor some combinations and penalize others.

\noindent From a pairing to a region.
A strong positive interaction can occur between two levels with low main effects. To prioritize combinations with high yield potential, we add the interaction to the two main effects. Let $C_e=\{(x_i,x_j):x\in\mathcal P\}$ be the distinct cells present in the pool. For $k_e=\max(1,\lceil0.25|C_e|\rceil)$, we construct
\begin{equation}\label{eq:organic-regions}
\begin{aligned}
s_e(a,b)&=\hat m_i(a)+\hat m_j(b)+\hat\tau_{ij}(a,b),\\
C_e^+&=\operatorname{Top}_{k_e}(C_e\,;\,s_e),\\
R_e&=\{x\in\mathcal P:(x_i,x_j)\in C_e^+\},\\
U_t&=\bigcup_{e\in A_t} R_e.
\end{aligned}
\end{equation}
We retain the $k_e$ highest-scoring cells, breaking ties by lexicographic order of the encoded levels. Every reaction matching a retained cell enters $R_e$, regardless of its other variables. We omit regions covering the entire pool and write $A_t=\{e\in E_t:R_e\ne\mathcal P\}$ for the remaining edges.

Suppose one edge favors ligand A with base 1 and another favors ligand A with solvent X. Either pairing admits a reaction to $U_t$. A reaction satisfying both belongs to both regions. A single leaf assignment cannot record these two memberships. Their overlap lets both edges contribute to the reaction's priority.

\noindent Combining evidence across edges.
For $A_t\ne\varnothing$, let $W_t=\sum_{e\in A_t}w_e$. For each $x\in U_t$, we measure how much edge weight supports its membership and how favorable its complete configuration appears:
\begin{equation}\label{eq:organic-signals}
\begin{aligned}
c_t(x)&=\frac{1}{W_t}\sum_{e\in A_t}w_e\mathbb I[x\in R_e],\\
\hat f_{G,t}(x)&=\sum_{j=1}^d\hat m_j(x_j)\\
&\quad+\frac{1}{W_t}\sum_{(i,j)\in A_t}
w_{ij}\hat\tau_{ij}(x_i,x_j).
\end{aligned}
\end{equation}
Only regions containing $x$ contribute to its consensus $c_t(x)$. In contrast, the graph score $\hat f_{G,t}$ counts each main effect once and averages signed contributions from all retained edges. Thus, an unfavorable pairing can lower the score even if another pairing admits $x$ to the union.

\noindent Composite graph prior.
Within a batch, the graph, regions, consensus and graph scores stay fixed. At batch slot $b$, let $P_{t,b}$ contain the unmeasured candidates yet to be selected and let $S_{t,b}=U_t\cap P_{t,b}$. After excluding earlier selections, we recompute ranks on $S_{t,b}$. For $n=|S_{t,b}|>1$, rank $\hat f_{G,t}$ in ascending order within $S_{t,b}$, averaging tied ranks. Set $r_{t,b}(x)=(\operatorname{rank}(x)-1)/(n-1)$, with $r_{t,b}=1$ for a singleton. We combine the two signals as
\begin{equation}\label{eq:organic-prior}
p_{t,b}(x)=
\begin{cases}
\tfrac12 c_t(x)+\tfrac12 r_{t,b}(x),&|A_t|>1,\\
r_{t,b}(x),&|A_t|=1.
\end{cases}
\end{equation}
With a single region, consensus is constant throughout it. With an empty $S_{t,b}$, we skip the prior and search globally.

\subsection{3.4 Graph-Assisted Closed-Loop BO}
\noindent Acquisition within the union.
We fit an exact \texttt{SingleTaskGP} to $\mathcal O_{t-1}$ using one-hot categorical features, input normalization and outcome standardization. Let $a_{t,b}(x)$ denote qLogEI~\citep{ament2023unexpected} with earlier selections in the current batch supplied as pending points. Following the principle of decaying prior guidance~\citep{hvarfner2022pibo}, our default decision is
\begin{equation}\label{eq:organic-acq}
\begin{aligned}
x_{t,b}&\in\operatorname*{arg\,max}_{x\in S_{t,b}}\bigl\{a_{t,b}(x)\\
&\hspace{3.9em}+\lambda_t\log(0.1+p_{t,b}(x))\bigr\},\\
\lambda_t&=\max\{0,1-(t-1)/12\}.
\end{aligned}
\end{equation}
The union determines which candidates compete, and the prior changes their ranking. From round 13 onward, qLogEI alone ranks the candidates in the union. The graph continues to determine membership.

\noindent Responding to stagnation.
To maintain exploration, we use a six-round heuristic that alternates local probes and global search during stagnation. An empty candidate set or a large acquisition gap can trigger global search sooner.

\noindent Global search.
Before applying Eq.~\eqref{eq:organic-acq}, we check whether $S_{t,b}$ is empty. We also track $h_t$, the number of consecutive completed rounds without an improvement in the best measured yield. If $S_{t,b}$ is empty, or if $b=1$ and $h_t$ is a positive multiple of six, we maximize $a_{t,b}$ over $P_{t,b}$. For nonempty $S_{t,b}$, we also search globally whenever $\max_{P_{t,b}}a_{t,b}-\max_{S_{t,b}}a_{t,b}\geq2.0$. This comparison uses the same unadjusted acquisition on both sets.

\noindent Local exploration.
If no global rule applies, we probe the incumbent's neighborhood on the first slot when $h_t\equiv3\pmod 6$. We find the minimum Hamming distance from the incumbent to $S_{t,b}$. If it is at most two, we maximize $a_{t,b}$ among candidates at that minimum distance. All other selections follow Eq.~\eqref{eq:organic-acq}.

\noindent Feedback.
Algorithm~\ref{alg:organic_bo} starts with $n_0$ conditions sampled uniformly without replacement from $\mathcal P$. After each batch, new yields update the GP and replace the corresponding predictions in the graph data. Before the next round, we repeat the weighted ridge comparisons and bootstrap fits. Edges can appear or disappear, and the favored combinations on an edge can change. Thus a previously excluded reaction can enter the union without another LLM query.

\begin{algorithm}[t]
\caption{Closed-Loop Optimization Procedure of \textbf{ORGANIC-BO}}
\label{alg:organic_bo}
\begin{algorithmic}[1]
\REQUIRE Eligible pool $\mathcal P$, regressor, $n_0,B,T$.
\ENSURE Observations $\mathcal O_T$ and best measured $x^\star$.
\STATE Predict $\hat y(x)$ once for all $x\in\mathcal P$.
\STATE Sample $D_0$ uniformly and measure its $n_0$ yields to form $\mathcal O_0$. Set $h_1=0$.
\FOR{$t=1,\ldots,T$}
\STATE Fit the GP to $\mathcal O_{t-1}$ and weight measured and predicted yields as in Section~3.2.
\STATE Learn $\mathcal G_t$ by Eqs.~\eqref{eq:organic-edges}--\eqref{eq:organic-table}. Build $U_t$ by Eq.~\eqref{eq:organic-regions}. If it is nonempty, compute Eq.~\eqref{eq:organic-signals}.
\STATE Set $P_{t,1}=\mathcal P\setminus D_{t-1}$ and $\mathcal B_t=\varnothing$.
\FOR{$b=1,\ldots,B$}
\STATE Set $S_{t,b}=U_t\cap P_{t,b}$ and use $\mathcal B_t$ as pending points for $a_{t,b}$.
\STATE Apply the global rules first, then the local probe. Otherwise use Eqs.~\eqref{eq:organic-prior}--\eqref{eq:organic-acq}.
\STATE Add $x_{t,b}$ to $\mathcal B_t$ and set $P_{t,b+1}=P_{t,b}\setminus\{x_{t,b}\}$.
\ENDFOR
\STATE Measure $\mathcal B_t$, append observations to obtain $\mathcal O_t$, and reset $h_{t+1}$ to zero on improvement or set it to $h_t+1$.
\ENDFOR
\STATE \textbf{Return} $\mathcal O_T$ and $x^\star\in\operatorname*{arg\,max}_{x\in D_T}y(x)$.
\end{algorithmic}
\end{algorithm}

\section{4 Experiments}
\begin{table}[t]
\centering
\begingroup\small
\setlength{\tabcolsep}{2.1pt}
\begin{tabular}{@{}lrrrrrrr@{}}
\toprule
Dataset & $|\mathcal{P}|$ & $d$ & $n_0$ & $B$ & Eval. & $D_0$ (\%)$\uparrow$ & Max (\%)$\uparrow$ \\
\midrule
Suzuki        & 5,702 & 6 & 50 & 5 & 145 & 94.84 & 100.00 \\
Arylation     & 3,915 & 4 & 34 & 3 &  91 & 87.61 & 100.00 \\
Buchwald-sub1 &   783 & 4 &  7 & 1 &  26 & 92.48 & 100.00 \\
Buchwald-sub2 &   779 & 4 &  7 & 1 &  26 & 43.93 &  68.25 \\
\bottomrule
\end{tabular}
\endgroup
\caption{Eligible pool size $|\mathcal P|$, recorded fields $d$, initial size $n_0$, batch size $B$ and total evaluations $n_0+19B$. $D_0$ reports the mean best initial yield over five initial designs per task. Max is the highest eligible yield.}
\label{tab:datasets}
\end{table}

\subsection{4.1 Reaction Benchmarks}
We evaluate four tasks from the ChemBOMAS suite~\citep{han2025chembomas} drawn from two reaction libraries. Suzuki~\citep{perera2018platform} contains 5,760 conditions with six recorded fields. Electrophile, nucleophile, ligand, base and solvent vary, while the catalyst is fixed. Arylation contains 3,955 Buchwald--Hartwig reactions spanning ligand, base, additive and aryl halide~\citep{ahneman2018predicting}. Buchwald-sub1 and Buchwald-sub2 are subsets of this same library, each with 792 conditions and a distinct set of three aryl halides.

We excluded the 1\% fine-tuning split for each reaction family (58 Suzuki, 40 Arylation and 40 Buchwald reactions, including 9 in sub1 and 13 in sub2). Methods shared each initial design and sampled without replacement for 19 rounds (Table~\ref{tab:datasets}). We used pool maxima only for evaluation.

\subsection{4.2 Baselines}

\noindent Vanilla BO uses a real-only BoTorch \texttt{SingleTaskGP} (input \texttt{Normalize}, outcome \texttt{Standardize}, exact MLL fitting) over one-hot categorical encodings with greedy batch \texttt{qLogEI} \citep{balandat2020botorch,ament2023unexpected} over the full remaining pool $\mathcal{P}_{\text{rem}}$.

\noindent CASMOPOLITAN \citep{wan2021think}. The official implementation (commit \texttt{0c9dd79}) uses the \texttt{transformed\_overlap} categorical kernel, \texttt{use\_ard=False}, copula-warped GP trained with 300 Adam steps ($\text{lr}=0.03$, \texttt{float32} CPU), augmented EI, Kriging believer batching, and default trust-region settings (\texttt{length\_init}=20, \texttt{length\_max}=30, \texttt{length\_min}=1, \texttt{failtol}=40, \texttt{succtol}=3, multiplier $1.5$, guided restart). We enumerate candidates within the region. Because $d \le 6$ and $T=19 < \text{failtol}=40$, it covers the full pool throughout.

\noindent COMBO \citep{oh2019combinatorial}. The official implementation (commit \texttt{9529eab}) places an ARD diffusion kernel on the Cartesian product of complete per-variable graphs, with horseshoe priors and slice sampling (99 burn-in + 1 initial sample; 10 posterior samples per query, 0 burn-in, thinning 1) and posterior-marginalized EI enumerated over $\mathcal{P}_{\text{rem}}$ on negated yields. Each reported round groups $B$ sequential queries with within-round feedback.

\noindent ChemBOMAS \citep{han2025chembomas}. We reconstruct the knowledge-driven MCTS and pseudo-assisted BO loop using UCB exploration constant $\kappa = 20$, persistent cosine pseudo-pruning ($0.95$), inverse-yield weighted pseudo-label subsampling, Mat\'ern-5/2 ARD GP, and \texttt{qLogEI} (512 Sobol QMC samples), reusing the upstream LLM-clustered reaction hierarchies (\texttt{o3-mini}/summary partitions from the ChemBOMAS repository).

\begin{table*}[t]
\centering
\setlength{\tabcolsep}{3pt}
\begin{tabular*}{\textwidth}{@{\extracolsep{\fill}}lcccccc@{}}
\toprule
& \multicolumn{4}{c}{Final best yield (\%) $\uparrow$ / First round $\downarrow$} & \multicolumn{2}{c}{Overall performance} \\
\cmidrule(lr){2-5}\cmidrule(lr){6-7}
Method & Suzuki & Arylation & Buchwald-sub1 & Buchwald-sub2 & nAUC $\uparrow$ & $\mathrm{SR}_{99}$ (\%) $\uparrow$ \\
\midrule
{Vanilla BO} & 98.41 / 12.0 & 99.44 / 7.6 & 99.23 / 10.4 & 63.44 / 10.6 & 94.32 & 55 \\
{CASMOPOLITAN} & 98.71 / 13.4 & 99.67 / 11.0 & 99.15 / 9.4 & 65.84 / 14.8 & 95.21 & 70 \\
{COMBO} & 98.62 / 10.8 & 97.58 / 13.6 & 97.67 / 14.6 & 62.92 / 11.8 & 93.06 & 35 \\
{ChemBOMAS} & 98.46 / 8.2 & 98.83 / 9.4 & 99.07 / 12.2 & 63.96 / 12.4 & 94.25 & 65 \\
\midrule
{\textbf{ORGANIC-BO}} & \textbf{99.22} / 3.6 & \textbf{99.77} / 6.0 & \textbf{99.81} / 4.8 & \textbf{67.96} / 5.4 & \textbf{98.08} & \textbf{80} \\
\bottomrule
\end{tabular*}
\caption{Mean final best yield and mean round of first attaining each run's own best over five paired seeds per task.}
\label{tab:performance}
\end{table*}

\subsection{4.3 Experimental Setup}
\begin{figure*}[t]
\centering
\includegraphics{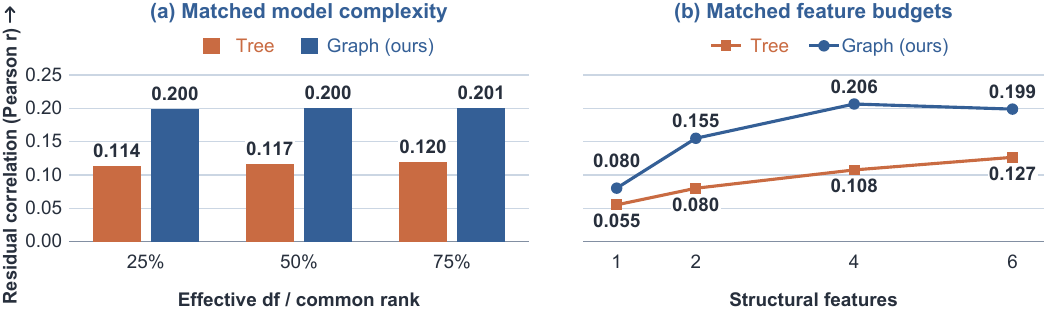}
\caption{Mean Pearson correlation between predicted and observed yield residuals on unqueried conditions at (a) matched effective degrees of freedom and (b) fixed feature budgets.}
\label{fig:coupling-representation}
\end{figure*}

\noindent Pseudo-label generation. All LLM-assisted methods use the same offline predictions. We adapt Llama~3.1-8B with LoRA~\citep{hu2022lora} ($r=8$, $\alpha=16$, dropout 0.1) in two stages, both using seed 42 and a learning rate of $10^{-4}$. We first train on 50,000 USPTO reactions for three epochs with a causal language modeling loss on condition tokens only (\texttt{bfloat16}, maximum length 512, effective batch size $5\times8=40$ across five GPUs with gradient accumulation).

We merge the adapter, freeze the backbone and fit a separate yield regressor for each family on its 1\% split. Each uses a new adapter on the query and value projections and a regression head ($4096\to1024\to1$) on the last non-padding token. We train for 100 epochs at a constant learning rate with maximum length 3,000 and batch size $2\times12=24$ across two GPUs. The loss is mean squared error plus $0.01\|\theta_{\rm head}\|_2^2$.

Prompts specify the reaction type and SMILES for reactants, products and categorical conditions, ending with \emph{``What is the yield of this reaction?''}. A single deterministic pass per candidate produces an unclipped scalar (\texttt{bfloat16} backbone, \texttt{float32} head, batch size 1). Fine-tuning and inference finished on July~9, 2026. BO requires no online LLM updates or API calls.

\begin{figure*}[t]
\centering
\includegraphics{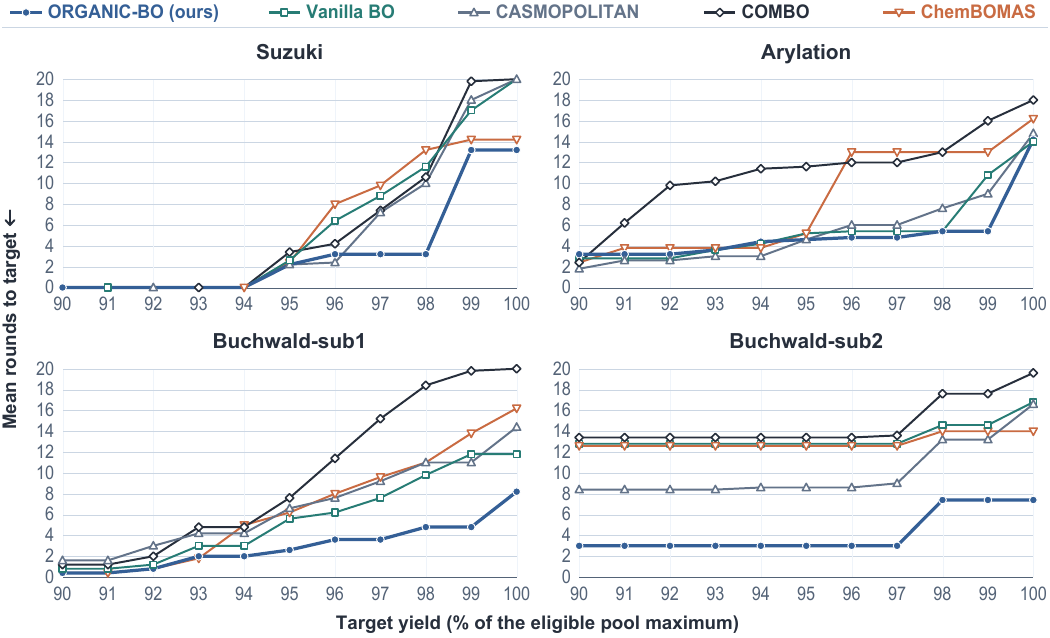}
\caption{Mean capped rounds to reach 90--100\% of the pool maximum over five seeds per benchmark.}
\label{fig:yield-targets}
\end{figure*}

\noindent Computing environment. Training and inference used Linux, NVIDIA A100-SXM4-40GB GPUs and PyTorch \texttt{2.6.0+cu126}. BO ran on Windows 11 (64-bit, build 26200) with an AMD Ryzen AI MAX+ 392 CPU (12 cores, 24 threads), 32~GB RAM, Python \texttt{3.12.14}, PyTorch \texttt{2.14.0} (capped at 2 CPU threads per trajectory), BoTorch \texttt{0.18.1}, GPyTorch \texttt{1.15.2}, NumPy \texttt{2.5.2}, SciPy \texttt{1.18.1}, scikit-learn \texttt{1.9.1}, and pandas \texttt{3.0.5}.

\noindent Evaluation protocol. BO comparisons use five paired initial designs per benchmark (20 runs per method). 
\noindent Metrics. With initialization at round 0, let $b_t=\max_{x\in D_t}y(x)$ and $y^\star$ be the eligible pool maximum. Each run first attains its final best $b_{19}$ at $T_{\mathrm{best}}=\min\{t:b_t=b_{19}\}$. We measure early progress by $\mathrm{nAUC}=\frac{100}{19}\sum_{t=1}^{19}b_t/y^\star$, the normalized area under the best-so-far curve.

For a common target, $T(\alpha)$ is the first round $t\geq0$ with $b_t\geq\alpha y^\star$, or 20 for a miss by round 19. Its mean reflects both speed and failures. $\mathrm{SR}_{99}$ is the percentage of runs reaching $0.99y^\star$ by round 19.

\noindent Representation diagnostics. We replayed 19 pre-batch snapshots per ORGANIC-BO run (five seeds per task, $100,200,\ldots,500$). Tree and graph models shared weighted labels and an additive baseline. We correlated predicted and true yields after removing main effects on unqueried conditions. Ridge fits matched effective degrees of freedom at 25\%, 50\% and 75\% of the minimum residualized rank across the tree and graph representations.

Statistical uncertainty. We estimated 95\% confidence intervals (CIs) using 10,000 paired bootstrap resamples within each benchmark. Across 20 paired runs, ORGANIC-BO improved nAUC over ChemBOMAS by 3.82 points (95\% CI [1.98, 5.52]) and reduced mean capped rounds to the 99\% target by 6.05 [2.55, 9.60] and mean rounds to each run’s final best by 5.60 [2.75, 8.45]. Across the four ablations, mean additional rounds ranged from 3.75 to 5.40, with all corresponding 95\% CIs excluding zero.

\begin{figure*}[!t]
\centering
\includegraphics{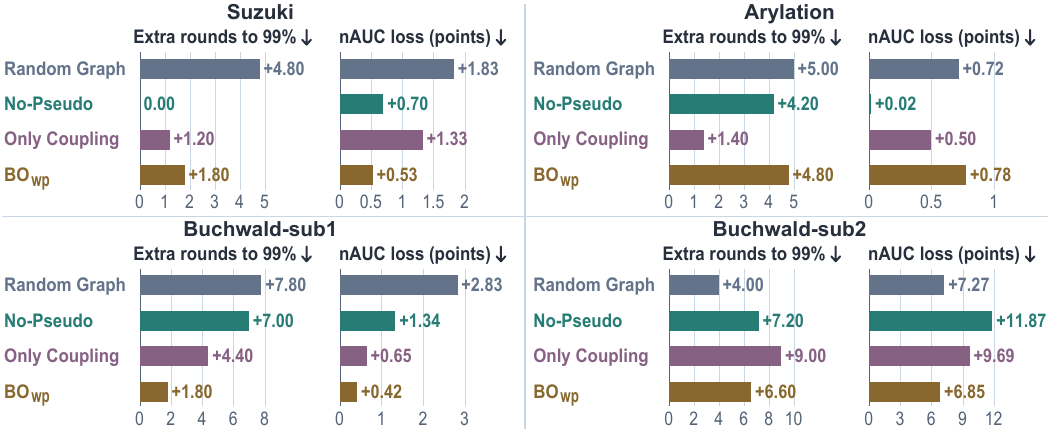}
\caption{Extra rounds to 99\% and nAUC loss versus ORGANIC-BO. Positive values favor ORGANIC-BO. Scales vary.}
\label{fig:component-gaps}
\end{figure*}

\subsection{4.4 Main Results}
\subsubsection{Non-Additive Coupling Representation}
Graph features yielded higher mean residual correlations at all matched complexities (Figure~\ref{fig:coupling-representation}a). At 50\% rank, tree and graph correlations were 0.1168 and 0.2002. At fixed feature budgets (Figure~\ref{fig:coupling-representation}b), graph features led on Suzuki and Arylation and averaged 0.1602 across all four tasks versus 0.0924 for trees. Regions overlapped without nesting in 212 of 380 snapshots (56\%).

\subsubsection{Optimization Efficiency}
ORGANIC-BO reached $0.99y^\star$ in 16/20 runs (80\%) versus 13/20 (65\%) for ChemBOMAS. Mean $T(0.99)$ was 7.70 for ORGANIC-BO, 12.80 for CASMOPOLITAN, 13.55 for Vanilla BO, 13.75 for ChemBOMAS and 18.30 for COMBO. Relative to ChemBOMAS, ORGANIC-BO reduced this score by 44\% and raised nAUC from 94.25 to 98.08.

The reduction was largest on Buchwald-sub1 (13.8 to 4.8), followed by Arylation (13.0 to 5.4), Buchwald-sub2 (14.0 to 7.4) and Suzuki (14.2 to 13.2) (Figure~\ref{fig:yield-targets}).

Across 20 paired runs, mean $T_{\mathrm{best}}$ fell from 10.55 rounds for ChemBOMAS to 4.95 for ORGANIC-BO (53\%, Table~\ref{tab:performance}).

\subsection{4.5 Ablation Study}
Random Graph replaces the learned graph with a label-independent random graph. No-Pseudo learns from measurements alone. Only Coupling retains the candidate union but removes the acquisition prior. $\mathrm{BO}_{\mathrm{wp}}$ replaces the graph with raw pseudo-label ranks while keeping the same real-only GP, \texttt{qLogEI}, prior decay, neighbor probe and stagnation fallback.

Compared with ORGANIC-BO, Random Graph and $\mathrm{BO}_{\mathrm{wp}}$ increased mean $T(0.99)$ by 5.40 and 3.75 rounds and reduced nAUC by 3.16 and 2.14 points, respectively. The latter comparison favors graph guidance over ranking the same pseudo-labels directly. No-Pseudo and Only Coupling added 4.60 and 4.00 rounds.

Without pseudo-labels, nAUC fell by 11.87 points on Buchwald-sub2 and 0.02 on Arylation, while mean $T(0.99)$ on Suzuki remained unchanged (Figure~\ref{fig:component-gaps}).

\section{5 Limitation and Conclusion}
ORGANIC-BO remains dependent on the quality of LLM-generated pseudo-labels, as inaccurate predictions can distort coupling estimates when experimental observations are scarce. Its current formulation focuses on pairwise categorical interactions, and evaluation on four offline reaction benchmarks leaves its applicability to broader chemical spaces and prospective laboratory settings to be established.
ORGANIC-BO explicitly organizes non-additive dependencies into a revisable graph, allowing multiple couplings to jointly guide experimental selection through overlapping regions. Across four benchmarks, graph features captured non-additive yield patterns more effectively on average than tree features, and ORGANIC-BO improved search efficiency under matched initialization and experimental budgets. These findings highlight the value of aligning search-space representations with the underlying dependency structure of chemical reactions.
\FloatBarrier
\bibliography{aaai2027}
\end{document}

%% file: authors.tex
\author{%
\begin{minipage}{0.95\textwidth}
\centering
\normalsize\bfseries
Yuhanqiu He$^{1}$\quad Xianwei Wu$^{2}$\quad Yuexiao Wang$^{2}$\quad Haowen Wang$^{3}$\\[2pt]
Longhan Zhang$^{5}$\quad Yao Yang$^{4,*}$\quad Jing Jiang$^{2,*}$\\[5pt]
\normalfont\small
$^{1}$Zhuhai College of Science and Technology, China\\
$^{2}$Shenzhen University of Advanced Technology, China\\
$^{3}$Siesta Lab, China\qquad $^{4}$Zhejiang Lab, China\\
$^{5}$The Hong Kong University of Science and Technology (Guangzhou), China\\[3pt]
\footnotesize $^{*}$Corresponding authors: \texttt{yangyao@zhejianglab.com}, \texttt{j.jiang@suat-sz.edu.cn}
\end{minipage}}